\documentclass[11pt]{article}

\usepackage[preprint]{acl}
\usepackage{times}
\usepackage{latexsym}
\usepackage[T1]{fontenc}
\usepackage[utf8]{inputenc}
\usepackage{microtype}
\usepackage{inconsolata}
\usepackage{graphicx}
\usepackage{booktabs}
\usepackage{amsmath,amssymb,mathtools}
\usepackage{xurl}

\title{CAPE-MoE: Context-Adaptive Pooling of Experts\\
for On-Device Language Models}
\author{%
  \textbf{Dongsheng Xu\textsuperscript{1} \quad
          Boheng Chen\textsuperscript{1} \quad
          Shuai Cao\textsuperscript{1} \quad
          Yu You\textsuperscript{1} \quad
          Hanyu Hu\textsuperscript{1}}\\
  \textbf{Libin Cen\textsuperscript{1} \quad
          Erdeji Sun\textsuperscript{2}\thanks{Work done during an internship at vivo AI Lab.} \quad
          Zhihao Wang\textsuperscript{1} \quad
          Yixuan Liao\textsuperscript{1}\thanks{Corresponding author (\texttt{yixuan.liao@vivo.com}).} \quad
          Xiaoxin Chen\textsuperscript{1}}\\[0.35em]
  {\normalfont\normalsize
   \textsuperscript{1}vivo AI Lab \qquad
   \textsuperscript{2}Sun Yat-sen University}%
}
\begin{document}
\maketitle

\begin{abstract}
Bringing frontier AI capabilities to smartphones is a central goal of on-device intelligence.
However, limited memory capacity and bandwidth constrain the scale of language models that can run locally.
In mixture-of-experts (MoE) models, coarse-grained subnetwork selection can markedly degrade quality by fixing expert choices across tokens. Dynamic expert loading supports token-level routing but can incur substantial flash traffic during prefill and additional reads at each decoding step.
We propose CAPE-MoE (Context-Adaptive Pooling of Experts), which refreshes a shared expert pool only at segment boundaries while preserving per-token expert selection.
At each MoE layer, the router retains the top-ranked experts of an anchor token.
To anticipate later tokens' needs, it selects additional candidates using the anchor's scores and the preceding segment's routing history.
To reduce the prefill overhead of a larger pool, we reuse first-stage representations for both second-stage routing and KV cache construction with SwiftKV while preserving full-depth decoding.
At matched expert-weight traffic per generated token, CAPE-MoE outperforms Static S-MoE ($S=16$) on all eight benchmarks after pretraining on 300B tokens and on all six after supervised fine-tuning, with comparable projected decoding throughput.
\end{abstract}

\begin{figure*}[t]
  \centering
  \includegraphics[width=\textwidth]{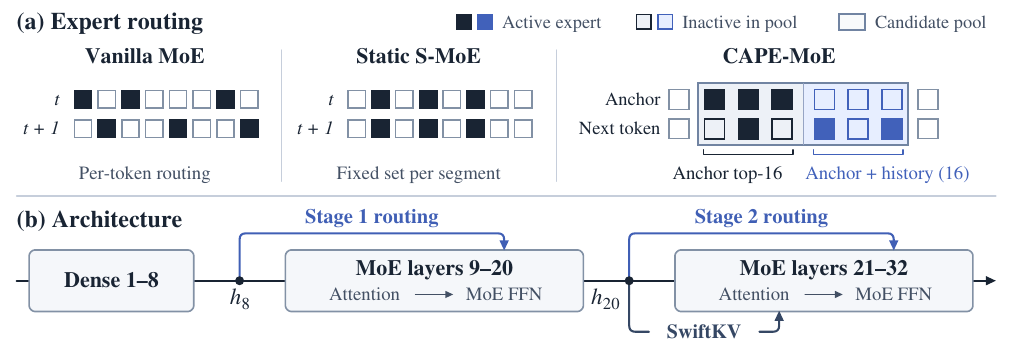}
  \caption{Expert routing and architecture of CAPE-MoE.
  (a) In this example, CAPE-MoE retains the top~16 experts of
  the segment's first token (the anchor). It selects 16 more (blue)
  by combining the anchor's routing probabilities with routing
  history from the preceding segment. Each token independently
  activates 16~experts from this layer-specific pool.
  (b) The router uses $h_8$ to select experts for layers 9--20.
  For layers 21--32, both routing and SwiftKV cache construction use
  $h_{20}$, the output of the first MoE stage.}
  \label{fig:moe-routing-comparison}
\end{figure*}

\section{Introduction}

Frontier language models are advancing rapidly, yet most language models running locally on smartphones still have fewer than four billion parameters.
Recent models for smartphones include Apple's AFM~3 Core~\citep{apple2026afm3}, Google's Gemini Nano~4~\citep{chang2026gemininano4}, BlueLM-2.5-3B~\citep{vivo2025bluelm25}, and Gemma~4 E2B and E4B~\citep{gemmateam2026gemma4}. This gap leaves users dependent on cloud services for many tasks that require more capable models. The recurring cost of cloud inference makes it harder to bring advanced AI within reach of a broader population.

Recent work has demonstrated smartphone deployment of 30B-class mixture-of-experts (MoE) models activating roughly 3B parameters per token~\citep{modelbest2026les}.
When DRAM cannot accommodate all expert weights, two common strategies are coarse-grained subnetwork selection~\citep{hou2025instruction} and dynamic expert loading~\citep{modelbest2026les,lin2026memorywall}. Reusing a fixed subnetwork prevents expert selection from adapting to token-specific representations, which can degrade model quality~\citep{kundu2026stepped}. Dynamic loading preserves this flexibility but requires flash reads for nonresident experts.
If scheduling cannot hide read latency, expert computation is delayed.

On an iPhone 18 Pro Max, MiniCPM-V 4.7 (35B-A3B) reaches only
3.38 tokens/s with basic on-demand expert loading. Lookahead scheduling,
storage optimization, and mixed-precision quantization raise decoding
throughput to 17.16 tokens/s without speculative decoding.
Prefill throughput nevertheless remains 113.6--176.1 tokens/s,
depending on input length~\citep{modelbest2026les}.
For long inputs, prompt processing therefore remains a substantial
source of time-to-first-token latency, motivating architectural
reductions in both expert-weight transfers and prefill computation.

At a fixed transfer budget, refreshing a larger expert pool less often gives each token more choice but requires the router to anticipate demand further ahead. EMO~\citep{wang2026emo} uses document-wide routing statistics to select pools during pretraining. In autoregressive decoding,
the router must choose a pool for a 32-token segment using only the first token (the \emph{anchor}) and prior context.

We propose CAPE-MoE, which refreshes each layer's expert pool only at segment boundaries. Within each segment, every token independently selects its active experts from that pool.
We retain the anchor's top-ranked experts. To anticipate future demand, we select additional candidates by combining the anchor's routing probabilities with the preceding segment's mean top-16 routing distribution.
Later tokens often favor experts outside the anchor's top 16. CAPE-MoE covers more of these preferences while retaining a larger share of the pool across segments (Figure~\ref{fig:routing-analysis}).

With uniform batching on mobile NPUs~\citep{zhang2026estream},
each token uses only 16 of the 32 candidate outputs computed
in parallel per layer during prefill. To offset the extra computation,
we apply SwiftKV's SingleInputKV~\citep{qiao2025swiftkv} at
layer 20, halving the number of MoE layers that process the
full prompt (Appendix~\ref{app:latency-estimate}).
We reuse the first MoE stage's output at this boundary to
select experts for layers 21--32 (Figure~\ref{fig:moe-routing-comparison}(b)).
With SingleInputKV, this second routing stage lowers cross-entropy (Table~\ref{tab:component-ablation}).

Our contributions are threefold.

\begin{enumerate}
  \item We introduce a segment-level expert pooling architecture that decouples expert residency from token-level activation and uses routing history to anticipate the expert demands of future tokens.

  \item To offset the prefill overhead of expert pools, we integrate two-stage routing with SwiftKV. Only the first MoE stage processes the full prompt. We reuse its output to select
  experts and build KV caches for the second stage.

  \item We pretrain 10B-parameter MoE models (1B active per token) from scratch on 300B tokens each. At matched expert-weight traffic per generated token, CAPE-MoE's gains over Static S-MoE ($S=16$) average 3.52 percentage points after pretraining (Table~\ref{tab:pretraining-results})
  and 5.74 after fine-tuning (Table~\ref{tab:sft-results}). For 8,192-token contexts, projected throughput is 17\% higher for prefill and comparable for decoding.
\end{enumerate}

\section{Related Work}

\paragraph{Language models on smartphones.}
Compact dense Transformers remain the default. Examples include MobileLLM,
Apple's 3B on-device model, and Gemma~3 1B~\citep{liu2024mobilellm,gunter2024apple,team2025gemma}.
Scaling them increases computation per token and the DRAM footprint
of their weights. MoE models can increase capacity without activating
more experts per token.
MobileMoE matched dense baselines at 25--50\% of their inference FLOPs~\citep{chen2026mobilemoe}.
Keeping all experts in DRAM limits model size.

\paragraph{Fixed subnetworks and dynamic expert loading.}
Apple's AFM~3 Core Advanced periodically refreshes a fixed
expert subnetwork during generation~\citep{apple2026afm3,hou2025instruction}.
Stepped MoE fixes the active experts for each segment. Longer segments improve weight reuse but can sharply reduce accuracy~\citep{kundu2026stepped}.

Alternatively, Edge0 and MiniCPM-V~4.7 preserve token-level
routing through expert prediction and
prefetching~\citep{lin2026memorywall,modelbest2026les}.
However, limited flash bandwidth makes decoding sensitive
to expert transfers, and prefetch misses introduce additional
latency. During prefill, different prompt positions can select
different experts, substantially expanding the set of weights
that must be loaded. Even with lookahead scheduling and storage
optimizations, MiniCPM-V~4.7 reports prefill throughput of
113.6--176.1 tokens/s on an iPhone~18 Pro Max~\citep{modelbest2026les}.

CAPE-MoE decouples expert residency from activation.
It keeps the resident pool fixed for a segment while letting each
token choose which experts to activate.

\paragraph{Expert-pool routing.}
EMO~\citep{wang2026emo} encourages modular specialization by restricting
token-level routing to a document-specific expert pool during pretraining.
It selects this pool by averaging routing probabilities over the entire
document. At a segment boundary, however, the router cannot average
over tokens that have yet to be generated.
For selective deployment, EMO uses validation examples to choose a
domain-specific expert subset that remains fixed during generation.

During decoding, Millie~2~\citep{krause2026millie} uses the preceding
layer's hidden state to update the expert pool for each token,
favoring resident experts.
\citet{shen2026temporally} train a controller to decide when to
refresh each layer's expert pool.
Both methods add expert pooling during post-training.
We pretrain CAPE-MoE from scratch with segment-level expert pooling
and token-level routing.
At fixed segment boundaries, we refresh each layer's pool using
the new anchor's scores and the preceding segment's routing statistics.

\paragraph{Cross-layer KV construction.}
Sharing keys and values across layers can accelerate prefill through early exit~\citep{sun2024you}
and reduce cache size~\citep{brandon2024reducing}.
SwiftKV's SingleInputKV~\citep{qiao2025swiftkv} builds later layers' KV caches
from an earlier layer's output, so most prompt tokens skip
those layers' attention and FFNs.
CAPE-MoE uses the output of the first MoE stage to both construct KV caches and select experts for subsequent layers, preserving SwiftKV's shortened prefill path.

\section{Method}

\label{sec:method}
CAPE-MoE combines the anchor's expert preferences with routing history
to build a pool for each MoE layer. Tokens in a segment share the
pool but select their active experts independently.
To limit the prefill cost of larger pools, we apply SwiftKV after
the first MoE stage and use that stage's output for second-stage routing.

\subsection{Stagewise Architecture and Routing}
\label{sec:stagewise-routing}
Our 32-layer model activates approximately 1B of its 10B parameters per token.
Routing begins after eight dense layers, so expert scores for the same
anchor can vary with the preceding context.

Let $h_{j,t}$ be token $t$'s hidden state after layer $j$.
At the start of MoE stage $s$, router $R_s$ computes token $t$'s
logits for all 12 layers (Figure~\ref{fig:moe-routing-comparison}(b)).
Each row $\boldsymbol z_{\ell,t}$ of the $12\times E$ matrix
scores the $E=298$ routed experts in layer $\ell$.
\[
(\boldsymbol z_{\ell,t})_{\ell=9}^{20} = R_1(h_{8,t}),\quad
(\boldsymbol z_{\ell,t})_{\ell=21}^{32} = R_2(h_{20,t}).
\]
$R_1$ and $R_2$ share a front end (RMSNorm, a
$1{,}536\!\to\!512$ projection, and SiLU) and use layer-specific
output heads.

\subsection{Segment-Level Pools and Token-Level Routing}
\label{sec:segment-pools}

\begin{figure}[t]
  \centering
  \includegraphics[width=\columnwidth]{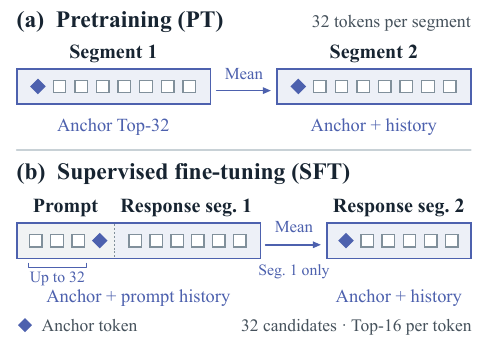}
  \caption{PT and SFT routing. Diamonds mark anchor tokens. Each outlined box groups tokens that share a candidate pool, and arrows show where the next pool's mean routing probabilities come from.}
  \label{fig:pt-sft-routing}
\end{figure}

\paragraph{Constructing a pool.}
During pretraining, we partition each sequence into segments of
$S=32$ tokens. For segment $c$, let $a_c$ denote the position of
its first token, which serves as the anchor
(Figure~\ref{fig:pt-sft-routing}(a)). For each layer $\ell$, we compute
$\boldsymbol p_{\ell,t}=\operatorname{softmax}(\boldsymbol z_{\ell,t})$ over
all $E$ routed experts. At the start of segment $c$, we reserve
$K=16$ of the $P=32$ slots in the pool $\mathcal P_{\ell,c}$ for the
anchor's highest-probability experts. For each preceding token $u$,
let $\mathcal U_{\ell,u}$ be its top-$K$ set over all $E$ experts.
For the remaining slots, we combine the anchor's probabilities with routing history to obtain
\begin{equation}
\begin{aligned}
  q_{\ell,u,e}
    &= \frac{\mathbb{I}\{e\in\mathcal U_{\ell,u}\}\,p_{\ell,u,e}}
       {\sum_{i\in\mathcal U_{\ell,u}}p_{\ell,u,i}},\\
  \overline{\boldsymbol q}_{\ell,c-1}
    &= \frac{1}{|\mathcal H_c|}
       \sum_{u\in\mathcal H_c}\boldsymbol q_{\ell,u},\\
  \boldsymbol r_{\ell,c}
    &= (1-\lambda)\,\boldsymbol p_{\ell,a_c}
       + \lambda\,\overline{\boldsymbol q}_{\ell,c-1},
\end{aligned}
  \label{eq:pool-score}
\end{equation}
where $\mathcal H_c$ indexes valid tokens in segment $c-1$
and $\lambda\in[0,1]$ weights the mean of their renormalized
top-$K$ distributions. Each $\mathcal U_{\ell,u}$ may include
experts outside $\mathcal P_{\ell,c-1}$.

Let $\mathcal E=\{1,\ldots,E\}$ index all routed experts.
Given an expert score vector $\boldsymbol v\in\mathbb R^E$,
let $T_k(\boldsymbol v,D)$ denote the $k$ highest-scoring
experts in $D\subseteq\mathcal E$. The anchor's top-$K$ set
and the pool are
\[
\begin{aligned}
  \mathcal B_{\ell,c}
    &= T_K(\boldsymbol p_{\ell,a_c},\mathcal E),\\
  \mathcal P_{\ell,c}
    &= \mathcal B_{\ell,c}\cup
       T_{P-K}(\boldsymbol r_{\ell,c},\mathcal E\setminus\mathcal B_{\ell,c}).
\end{aligned}
\]
For the first segment,
the pool consists of the anchor's top-$P$ experts. Because
$\mathcal P_{\ell,c}$ depends only on tokens at or before the anchor, it can
be fixed for the whole segment during autoregressive decoding.

\paragraph{Executing experts.}
For a token at position $t$ in segment $c$, let
$\mathcal A_{\ell,t}=T_K(\boldsymbol z_{\ell,t},\mathcal P_{\ell,c})$. For each selected expert $e$, its contribution to the routed FFN output is weighted by
\begin{equation}
  w_{\ell,t,e} =
  \frac{\exp(z_{\ell,t,e})}
       {\sum_{i\in\mathcal A_{\ell,t}}\exp(z_{\ell,t,i})}.
  \label{eq:selected-softmax}
\end{equation}
The layer also evaluates two shared experts for every token, with separate sigmoid gates computed from the layer-local FFN input. Each layer can keep the same $P$ routed experts resident for the segment while tokens select different subsets.

\paragraph{Prompt-aware routing during SFT.}
In each turn, the final prompt token anchors the initial pool at
each MoE layer (Figure~\ref{fig:pt-sft-routing}(b)).
We retain the anchor's top-$K$ experts and select the remaining
$P-K$ experts using Eq.~\eqref{eq:pool-score}.
We compute the history term by averaging $\boldsymbol q_{\ell,u}$
over up to 32 valid prompt tokens immediately preceding the anchor.
The prompt and the first $S$ response input tokens share this pool.
For each subsequent response segment, we use its first token as the anchor and reserve its top-$K$ experts. We fill the remaining $P-K$ slots using Eq.~\eqref{eq:pool-score}, with the history mean computed over the input tokens in the preceding response segment.
Each token still selects its own top-$K$ experts within the pool.

\subsection{Shared Boundary for Routing and KV Construction}
\label{sec:swiftkv-prefill}

At layer 20, we integrate second-stage expert scoring with
SingleInputKV from SwiftKV~\citep{qiao2025swiftkv}.
The representation $h_{20,t}$ incorporates the first MoE stage's
transformations and supplies expert scores for layers 21--32.
SingleInputKV uses representations from this same boundary to
construct the KV caches for layers 21--32 without relying on
hidden states computed within those layers.

Each layer in the second stage applies its own input RMSNorm and
its own key and value projections to $h_{20,t}$. Queries are computed
from the hidden state entering that layer. These projections are
trained jointly with the rest of the model. Both second-stage expert
scores and K/V entries can therefore be obtained before executing
attention and FFNs in layers 21--32.

During optimized prefill, layers 1--20 process the full prompt. In layers 21--32, we construct K/V entries for all prompt tokens, compute routing scores for at most the last 33 tokens, and
execute attention and FFNs only for the final token to produce the logits for the first generated token. Each subsequent decode token executes all 32 layers and appends its layer-specific K/V entries to the caches. The prefill operation counts follow this execution path in Appendix~\ref{app:latency-estimate}.

\section{Experiments}

\begin{table*}[t]
  \centering
  \begingroup
  \small
  \setlength{\tabcolsep}{2pt}
  \newcommand{\pthead}[1]{\begin{tabular}{@{}c@{}}#1\end{tabular}}
  \begin{tabular*}{\textwidth}{@{\extracolsep{\fill}}lcccccccccc@{}}
    \toprule
    Model & \pthead{Train\\CE$\downarrow$} & \pthead{Val\\CE$\downarrow$} & MMLU & CMMLU & C-Eval & ARC-C & HellaSwag & GSM8K & BBH & \pthead{LAMBADA-\\OpenAI} \\
    \midrule
    Vanilla MoE & 1.786 & 2.508 & 45.72 & 45.53 & 44.58 & 45.82 & 63.50 & 28.35 & 39.49 & 58.55 \\
    \midrule
    Static S-MoE ($S=1$) & 1.801 & 2.538 & 43.47 & 43.78 & 42.35 & 42.75 & 61.42 & 24.94 & 39.64 & 59.12 \\
    Static S-MoE ($S=8$) & 1.841 & 2.585 & 39.76 & 40.64 & 40.12 & 43.00 & 59.02 & 26.46 & 37.99 & 55.39 \\
    Static S-MoE ($S=16$) & 1.861 & 2.613 & 35.94 & 39.86 & 40.42 & 38.14 & 56.97 & 21.08 & 35.21 & 56.59 \\
    Static S-MoE ($S=32$) & 1.888 & 2.651 & 34.87 & 38.12 & 39.52 & 39.16 & 54.63 & 21.30 & 35.52 & 53.49 \\
    \midrule
    \textbf{CAPE-MoE} ($S=32$) & 1.815 & 2.562 & 41.63 & 41.29 & 42.79 & 43.60 & 59.15 & 25.32 & 40.28 & 58.30 \\
    \midrule
    $\Delta$ vs.\ Static ($S=16$) & $-0.046$ & $-0.051$ & $+5.69$ & $+1.43$ & $+2.37$ & $+5.46$ & $+2.18$ & $+4.24$ & $+5.07$ & $+1.71$ \\
    $\Delta$ vs.\ Static ($S=32$) & $-0.073$ & $-0.089$ & $+6.76$ & $+3.17$ & $+3.27$ & $+4.44$ & $+4.52$ & $+4.02$ & $+4.76$ & $+4.81$ \\
    \bottomrule
  \end{tabular*}
  \endgroup
  \caption{Results at 300B tokens.
  We report per-token cross-entropy on the final 5B tokens (Train CE)
  and 33,526 validation examples (Val CE).
  $\Delta$ is CAPE-MoE minus Static S-MoE at matched
  expert-weight traffic per generated token ($S=16$) or segment length ($S=32$).
  Benchmark scores are percentages, with $\Delta$ in percentage points.}
  \label{tab:pretraining-results}
\end{table*}

\subsection{Experimental Setup}
\paragraph{CAPE-MoE.}
The 32-layer decoder has a hidden width of 1,536. Eight dense layers (FFN intermediate width 1,920) precede two 12-layer MoE stages. The second uses SwiftKV's SingleInputKV. Grouped-query attention uses 24 query heads and 4 key/value heads, each of dimension 128. Each MoE layer has 298 routed and 2 shared experts, all with intermediate width 288. Within each 32-token segment, tokens share a pool of 32 routed experts per layer. Each token independently selects 16 from the pool and activates both shared experts. In Eq.~\eqref{eq:pool-score}, $\lambda = 0.75$ performs best in our hyperparameter ablations and is used throughout.

\paragraph{Static S-MoE.}
Following Stepped MoE~\citep{kundu2026stepped}, we pretrain fixed-budget baselines with segment lengths of 1, 8, 16, and 32 tokens. Each has 8 dense layers and 24 MoE layers, matching CAPE-MoE's expert counts and widths. Static S-MoE uses single-stage routing and layer-local K/V projections. During pretraining, the router uses each segment's first-token representation after the dense prefix to select 16 routed experts per MoE layer. All tokens in the segment use that layer's fixed set and both shared experts.

\paragraph{Vanilla MoE.}
Each of the 32 layers has its own token-level router. Static S-MoE and CAPE-MoE use 8 dense layers followed by 24 MoE layers. To keep total and active parameter counts comparable, each Vanilla MoE layer has 128 routed experts (intermediate width 512) and activates 8 per token.
Excluding token embeddings and the output projection, Vanilla MoE has 10.02B total and 0.96B active parameters, compared with 9.98B and 1.00B for CAPE-MoE. All models have identical hidden and attention dimensions.

\paragraph{Training protocol.}
All models share hyperparameters within each training stage. We use AdamW with BF16 computation, FP32 master weights, and gradient clipping at 1.0. We pretrain each model on 300B tokens from the same text-only corpus with $(\beta_1,\beta_2)=(0.9,0.95)$ and a weight decay of 0.1. Each global batch contains 6,144 sequences of 4,096 tokens. The learning rate rises linearly to $7.5\times10^{-4}$ over about 5B tokens and stays near that peak. We average training cross-entropy over the final 5B tokens.

For supervised fine-tuning, we initialize Vanilla MoE, Static S-MoE ($S \in \{16,32\}$), and CAPE-MoE from their respective 300B-token checkpoints. All four use the same set of about 700,000
text-only conversations, with up to 8,192 tokens per sequence and 1,024 sequences per global batch.
Fine-tuning uses $(\beta_1,\beta_2)=(0.9,0.98)$ and a weight decay of 0.05, with a peak learning rate of $1.5\times10^{-5}$ and cosine decay. We evaluate the checkpoints after 1,500 updates, with training loss computed only on assistant response tokens.

\begin{figure*}[t]
  \centering
  \includegraphics[width=0.93\textwidth]{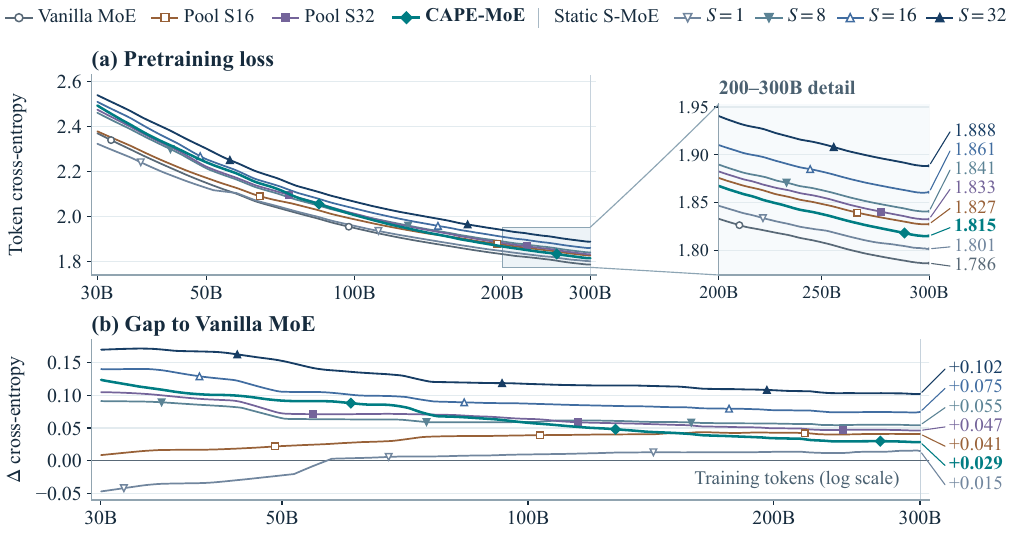}
  \caption{Pretraining loss from 30B to 300B tokens.
  (a) Training cross-entropy for each model and (b) its difference
  from Vanilla MoE at matched token counts.}
  \label{fig:pretraining-loss}
\end{figure*}

\subsection{Pretraining}

\subsubsection{Pretraining Data}
By token count, the corpus is about 48\% web text, 24\% knowledge
and reference material (e.g., papers and books), and 20\% code and
software repository content. Question answering, exams, math,
and instruction data together account for 5\%, and translation and
other text for 3\%.

\subsubsection{Evaluation}
We assess next-token prediction with validation cross-entropy~\citep{pachocki2026perplexity}.
Table~\ref{tab:pretraining-results} reports Train CE, Val CE, and scores on eight benchmarks.
We segment prompts as in pretraining.
Figure~\ref{fig:pretraining-loss} tracks Train CE and its gap to Vanilla MoE at matched token counts.

\noindent\textbf{Subject knowledge.}
We use up to five in-context examples for MMLU~\citep{hendrycks2021mmlu}
in English. For the Chinese benchmarks, we use five for
CMMLU~\citep{li2024cmmlu} and up to five for C-Eval~\citep{huang2023ceval}.

\noindent\textbf{Reasoning.}
We use 25 in-context examples for ARC-Challenge~\citep{clark2018arc}.
For commonsense reasoning on HellaSwag~\citep{zellers2019hellaswag},
we rank four endings by mean token log probability.
We use four chain-of-thought examples for GSM8K~\citep{cobbe2021gsm8k}
and three for BIG-Bench Hard (BBH)~\citep{suzgun2023bbh}.

\noindent\textbf{Contextual prediction.}
We test zero-shot final-word prediction on
LAMBADA-OpenAI~\citep{paperno2016lambada,radford2019language}.

\begin{table}[!b]
  \centering
  \begingroup
  \small
  \setlength{\tabcolsep}{3pt}
  \begin{tabular*}{\columnwidth}{@{\extracolsep{\fill}}lrrr@{}}
    \toprule
    Configuration & Prefill & Decode & Decode flash \\
    \midrule
    Vanilla MoE & 970 & 4.1 & 113.25 \\
    Static S-MoE ($S=1$) & 6,515 & 15.63 & 95.55 \\
    Static S-MoE ($S=8$) & 6,515 & 45.16 & 11.94 \\
    Static S-MoE ($S=16$) & 6,515 & 52.20 & 5.97 \\
    Static S-MoE ($S=32$) & 6,515 & 56.61 & 2.99 \\
    CAPE-MoE ($S=32$) & 7,634 & 52.12 & 5.97 \\
    \bottomrule
  \end{tabular*}
  \endgroup
  \caption{Projected smartphone throughput (tokens/s, batch size 1).
  Segmented models use one expert set or pool per layer throughout
  prefill (8,192 tokens). Decoding assumes 8,192 cached tokens
  and 50\% expert reuse. \emph{Decode flash} is flash-to-DRAM traffic
  for routed expert weights (MB/token).
  See Appendices~\ref{app:decode-model} and~\ref{app:latency-estimate}.}
  \label{tab:decode-estimates}
\end{table}

\subsubsection{Main Results}

\paragraph{Static routing baselines.}
Longer static segments trade routing flexibility for expert-weight reuse. With the same number of active experts per token, increasing $S$ from 1 to 32 raises projected decoding throughput from 15.63 to 56.61~tokens/s but also raises Train CE at 300B tokens from 1.801 to 1.888 (Tables~\ref{tab:pretraining-results} and~\ref{tab:decode-estimates},
Figure~\ref{fig:pretraining-loss}). At $S=1$, Static S-MoE and Vanilla MoE both route every token,
yet Static S-MoE's Train CE is 0.015 higher. Static S-MoE uses the dense prefix's output to select experts for all MoE layers, while Vanilla MoE uses each layer's own input. To let earlier MoE layers inform later expert choices, CAPE-MoE routes again after the first MoE stage.

\paragraph{CAPE-MoE quality and throughput.}
At equal expert-weight traffic (5.97~MB/token assuming 50\% reuse), CAPE-MoE ($S=32$) lowers Train CE by 0.046 and outperforms Static S-MoE ($S=16$) on all eight benchmarks. The gains are significant (two-sided paired permutation tests, Holm-adjusted $p<0.05$).
Projected decoding throughput is nearly identical (52.12 vs.\ 52.20~tokens/s).
Compared with Static S-MoE ($S=8$), CAPE-MoE lowers Train CE by 0.026 and increases decoding throughput by 15.4\%.

At matched segment length ($S=32$), CAPE-MoE outperforms Static S-MoE on all eight benchmarks and closes 72\% of the baseline's Train CE gap to Vanilla MoE. On HellaSwag, it recovers 4.52 of
the 6.79 points Static S-MoE loses as $S$ increases from 1 to 32. CAPE-MoE retains 92\% of the $S=32$ baseline's decoding throughput despite higher traffic (5.97 vs.\ 2.99~MB/token).

From 150B to 300B tokens, CAPE-MoE's Train CE stays about 0.04 below Static S-MoE's at $S=16$ and 0.07 below it at $S=32$ (Figure~\ref{fig:pretraining-loss}).

\subsubsection{Ablation Studies}

\begin{table}[t]
  \centering
  \begingroup
  \small
  \setlength{\tabcolsep}{1pt}
  \newcommand{\abhead}[1]{\begin{tabular}{@{}c@{}}#1\end{tabular}}
  \begin{tabular*}{\columnwidth}{@{\extracolsep{\fill}}lccrrr@{}}
    \toprule
    Model & \abhead{Train\\CE$\downarrow$} & \abhead{Val\\CE$\downarrow$} & MMLU & C-Eval & HellaSwag \\
    \midrule
    Static & 1.888 & 2.651 & 34.87 & 39.52 & 54.63 \\
    Pool & 1.833 & 2.584 & 35.52 & 37.37 & 58.38 \\
    + SwiftKV & 1.830 & 2.577 & 39.87 & 39.90 & 58.90 \\
    + Stage 2 routing & 1.827 & 2.575 & 33.64 & 38.63 & \textbf{59.16} \\
    \textbf{+ Prev-Chunk} & \textbf{1.815} & \textbf{2.562} & \textbf{41.63} & \textbf{42.79} & 59.15 \\
    \bottomrule
  \end{tabular*}
  \endgroup
  \caption{Cumulative ablations from Static S-MoE to CAPE-MoE
  at 300B tokens ($S=32$).
  Benchmark scores are percentages.
  Bold indicates the best result in each column.}
  \label{tab:component-ablation}
\end{table}

\begin{table}[t]
  \centering
  \begingroup
  \small
  \setlength{\tabcolsep}{1pt}
  \newcommand{\sfthead}[1]{\begin{tabular}{@{}c@{}}#1\end{tabular}}
  \begin{tabular*}{\columnwidth}{@{\extracolsep{\fill}}lcccccc@{}}
    \toprule
    Model & IFEval & \sfthead{IFEval-\\FC} & \sfthead{Trivia\\QA}
      & MMLU & GSM8K & \sfthead{Human\\Eval} \\
    \midrule
    \textbf{Vanilla MoE} & \textbf{52.87} & \underline{15.17} & \textbf{29.16} & \textbf{34.22} & \textbf{32.60} & \textbf{19.51} \\
    \midrule
    Static $S{=}16$ & 41.77 & 10.80 & 15.79 & 26.48 & 17.36 & 12.80 \\
    Static $S{=}32$ & 43.25 & 9.83 & 14.76 & 25.98 & 21.30 & 9.76 \\
    \midrule
    \textbf{CAPE-MoE} & \underline{44.92} & \textbf{21.60} & \underline{26.66} & \underline{28.53} & \underline{23.12} & \underline{14.63} \\
    \bottomrule
  \end{tabular*}
  \endgroup
  \caption{SFT scores (\%) after 1,500 updates.
  Best scores are bold, and second-best scores are underlined.}
  \label{tab:sft-results}
\end{table}

\paragraph{Routing and KV construction.}
At $S=32$, \textbf{Static} fixes 16 experts per layer for each segment
(Table~\ref{tab:component-ablation}).
\textbf{Pool}, our single-stage variant, ranks experts per layer using $h_{8}$.
Each token independently selects 16 of the anchor's top 32.
Pooling alone lowers Val CE by 0.067 and yields 3.75 of
CAPE-MoE's 4.52-point HellaSwag gain over Static.

\textbf{+ SwiftKV} retains single-stage routing and uses SingleInputKV
to build the KV caches for layers 21--32 from $h_{20}$.
\textbf{+ Stage 2 routing} reuses $h_{20}$ to select experts for these layers.
These steps lower Val CE by 0.007 and 0.002, respectively,
and both improve HellaSwag.

\textbf{+ Prev-Chunk} retains the anchor's top 16 experts and
selects 16 more using anchor scores and the previous segment's
routing history (Eq.~\eqref{eq:pool-score}).
At fixed pool size and refresh interval, adding history lowers
Train CE by 0.012 and Val CE by 0.013.
MMLU rises by 7.99 points and C-Eval by 4.16, while HellaSwag
changes little ($-0.01$).

\paragraph{Prefill latency.}
For an 8,192-token prompt, SingleInputKV reduces CAPE-MoE's projected model-side time to first token (TTFT) from 1,686 to 1,073~ms at fixed routing and flash traffic. We project 1,257~ms for Static S-MoE (Table~\ref{tab:estimated-ttft}).

\subsection{Supervised Fine-Tuning}
\label{sec:sft-experiments}

\subsubsection{SFT Data}
We fine-tune on text-only conversations without explicit reasoning traces.
Among annotated single-turn examples, roughly 30\% involve writing,
30\% instruction following, and 10\% subject-specific question answering.
The remaining 30\% cover reasoning, math, coding, and function calling.

\subsubsection{Routing and Evaluation}

Static S-MoE selects 16 experts per MoE layer at the final prompt token and refreshes them every $S$ response input tokens.
CAPE-MoE retains that token's top 16 and selects 16 more by combining
its scores with routing statistics from earlier prompt tokens.
The prompt and the first 32 response input tokens share this pool
(Figure~\ref{fig:pt-sft-routing}(b)). Vanilla MoE routes each token independently.

\noindent\textbf{Instruction following.}
We report prompt-level strict accuracy on IFEval~\citep{zhou2023ifeval}.
For IFEval-FC~\citep{skripko2025ifevalfc}, we sample four responses
per prompt and report the fraction that correctly format the
specified function argument.

\noindent\textbf{Knowledge.}
We use five short-answer examples for TriviaQA~\citep{joshi2017triviaqa}.
On MMLU~\citep{hendrycks2021mmlu}, zero-shot prompts ask for the
letter of the correct option.

\noindent\textbf{Mathematical reasoning.}
GSM8K~\citep{cobbe2021gsm8k} uses 8-shot chain-of-thought chat prompts.

\noindent\textbf{Code generation.}
We report pass@1 from one sample per task on HumanEval~\citep{chen2021humaneval}.

\subsubsection{Fine-Tuning Results}

At matched expert-weight traffic per generated token, CAPE-MoE
outperforms Static S-MoE ($S=16$) on all six benchmarks
(Table~\ref{tab:sft-results}).
Its largest gains are on TriviaQA (10.87 percentage points)
and IFEval-FC (10.80 points). On TriviaQA, CAPE-MoE closes
81\% of Static S-MoE's gap to Vanilla MoE.

CAPE-MoE retains its pretraining advantage over Static S-MoE ($S=16$)
on MMLU and GSM8K.
It leads by 3.15 points on IFEval and doubles the IFEval-FC
score to 21.60\%, the highest among the four models.

When both models use $S=32$, CAPE-MoE outperforms Static S-MoE on all six benchmarks.

\begin{figure*}[t]
  \centering
  \includegraphics[width=\textwidth]{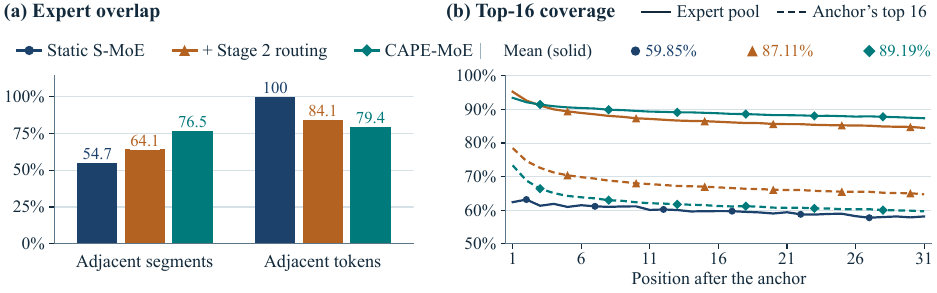}
\caption{Expert routing after 300B tokens ($S=32$).
  (a) Overlap between adjacent segments (available experts) and adjacent tokens within a segment (active experts).
  (b) Coverage of each non-anchor token's top~16 experts by the pool (solid) and the anchor's top~16 (dashed).
  Static S-MoE uses only the anchor's top~16.
  We average over 512 validation passages (384 tokens each), 24 MoE layers, and 11 segment boundaries per passage.}
  \label{fig:routing-analysis}
\end{figure*}

\subsection{Projected Throughput at 30B-A3B}
\label{sec:sec:projected-throughput}

To model CAPE-MoE at 30B-A3B, we increase the hidden and FFN
widths and the number of attention heads relative to 10B-A1B.
We retain all 32 layers, both routing stages, $E=298$ routed
experts per MoE layer, and $P=32$ candidates per pool.
For a single 8,192-token prompt, we project 2,898~tokens/s
during prefill.
With 8,192 cached tokens and 50\% expert reuse, we estimate
a decoding throughput of 24.26~tokens/s and a resident DRAM
footprint of 2.64~GB (Appendix Figure~\ref{fig:span-scale-throughput}).

\subsection{Expert Reuse and Token-Level Routing}
\label{sec:expert-reuse}
We use 512 validation passages to trace routing in three 10B-A1B
models pretrained on 300B tokens ($S=32$). Static S-MoE activates
the anchor's top 16 experts throughout the segment. The other two
models let each token select 16 experts from a shared pool of
32. In +~Stage~2 routing, the pool consists of the anchor's
top 32. CAPE-MoE retains the anchor's top 16 and selects the
other 16 by combining the anchor's scores with the preceding
segment's routing history (Eq.~\eqref{eq:pool-score}).

\paragraph{Expert reuse.}
Adjacent segments share 64.1\% of their candidates in
+~Stage~2 routing and 76.5\% in CAPE-MoE
(Figure~\ref{fig:routing-analysis}(a)). At each segment boundary,
CAPE-MoE replaces 34.5\% fewer candidates per layer on average.
Within segments, the fraction of active experts shared by
adjacent tokens falls from 84.1\% to 79.4\%. CAPE-MoE thus
keeps the pool more stable across segments while allowing
expert choices to vary more from token to token.

\paragraph{Anticipating later tokens' preferences.}
For each token after the anchor, we rank all 298 routed experts
by that token's logits. Coverage is the fraction of its top 16
in the pool (Figure~\ref{fig:routing-analysis}(b)). For Static
S-MoE, we compute these rankings only to measure coverage,
which averages 59.85\%.

At every position, later tokens share fewer of their top 16
experts with the anchor in CAPE-MoE than in +~Stage~2 routing
(dashed curves). Of the experts in later tokens' top 16 outside the anchor's top 16, the additional candidates
cover 71.34\% in CAPE-MoE and 60.00\% in +~Stage~2 routing.

Mean coverage rises from 87.11\% for +~Stage~2 routing to
89.19\% for CAPE-MoE (solid curves). CAPE-MoE has lower
coverage at the first two positions after the anchor but
higher coverage at all 29 remaining positions. At fixed pool
size and refresh interval, routing history thus helps the
router anticipate expert demand farther into the segment.

\section{Conclusion}
To anticipate later tokens' preferences, CAPE-MoE combines anchor scores with the preceding segment's routing history to expand the anchor's top-$K$ set into a shared pool.
The pool remains resident throughout the segment, while each token
selects its active experts independently.
At layer 20, the first MoE stage's output drives second-stage
routing and KV cache construction with SwiftKV's
SingleInputKV. Most prompt tokens skip attention and FFNs in
layers 21--32, while decoding retains full depth.
At matched expert-weight traffic per generated token, CAPE-MoE outperforms Static S-MoE ($S=16$) on all eight benchmarks after 300B-token pretraining and all six after SFT. Projected decoding throughput is similar.

\section*{Limitations}
We evaluate model quality at 10B-A1B and project deployment costs for larger models. Future work will assess the impact of 3-bit weight quantization on model quality and validate our projections for prefill and decoding throughput with end-to-end measurements on smartphones.



\bibliography{references}

\clearpage
\appendix

\section{Additional Details}
\subsection{Analytical Decode Throughput}
\label{app:decode-model}
 
\paragraph{Deployment assumptions.}
\citet{kundu2026stepped} estimate decoding latency for Stepped MoE using an NPU simulator.
We model batch-one autoregressive decoding with 8,192 cached tokens, 3-bit weights and an 8-bit KV cache. We assume 75\% utilization of 85~GB/s peak LPDDR5X bandwidth and 30\% utilization of 100~TOPS peak compute, giving 63.75~GB/s and 30~TOPS, respectively. We use the same
effective compute rate for linear layers and attention.

On the target device with dual-channel UFS~4.1 storage,
we measured effective flash bandwidths of 0.5~GB/s for random
reads and 2.0~GB/s for bulk reads. Vanilla MoE selects experts at each layer, so we use the
measured random-read bandwidth of 0.5~GB/s to model
access to noncontiguous expert weights. Static S-MoE and
CAPE-MoE select experts for a group of layers in advance,
allowing us to model their transfers as bulk reads. We use
these rates for both prefill and decoding. The decode model
assumes no overlap between flash transfers and computation
and adds 5~ms per token for scheduling and other operators.
 
\paragraph{Expert-weight traffic.}
Let $L_{\mathrm{MoE}}$ be the number of MoE layers, $d$ the model width,
$h_e$ the expert intermediate width, and $b_w=3/8$ the number of bytes per
weight. For a per-layer set of $M$ routed experts
refreshed every $S$ tokens, let $r$ be the fraction retained from the
previous set. The average flash traffic in bytes per token is
\begin{equation}
  D_{\mathrm{flash}}
  = \frac{L_{\mathrm{MoE}} M(1-r)(3 d h_e) b_w}{S}.
\end{equation}
We use $r=0.5$ as a common reference for expert reuse across successive refreshes. For the 10B configuration, $d=1536$ and $h_e=288$, and both segmented models use $L_{\mathrm{MoE}}=24$. The set size is $M=16$ for Static S-MoE and $M=P=32$ for CAPE-MoE.
Static S-MoE ($S=16$) and CAPE-MoE ($S=32$) both have $M/S=1$, so their average flash traffic per generated token is equal for any common $r$. For Vanilla MoE, $(L_{\mathrm{MoE}},M,h_e,S)=(32,8,512,1)$ gives $113.25$ MB/token. The active weights are read from DRAM at every token.
 
\paragraph{Token time and throughput.}
Per-token DRAM traffic consists of weight reads $D_{\mathrm{w}}$ and KV
traffic $D_{\mathrm{KV}}$. Weight reads cover attention, FFNs, routing
and the 101,061-output LM head. Vanilla MoE uses a $d\times128$ router in each layer.
Static S-MoE evaluates all 24 layer-specific heads at each segment
refresh and amortizes the selector cost over $S$ tokens.
During decoding, CAPE-MoE applies the shared $d\to d/3$ projection
twice per token, evaluating 12 layer-specific heads at each stage.
Each head produces 298 expert logits. Each layer reads past K/V pairs and appends the current pair to the cache. Token time in seconds is
\begin{equation}
\begin{aligned}
  T_{\mathrm{token}}
  &= \frac{D_{\mathrm{flash}}}{B_{\mathrm{flash}}}
     + \frac{D_{\mathrm{w}}+D_{\mathrm{KV}}}{B_{\mathrm{DRAM}}}\\
  &\quad + \frac{O_{\mathrm{lin}}}{F_{\mathrm{lin}}}
     + \frac{O_{\mathrm{attn}}}{F_{\mathrm{attn}}} + t_0 ,
\end{aligned}
\end{equation}
Here $O$ counts two operations per linear multiply--accumulate and
includes both attention products. $B$ and $F$ are effective bandwidth
and compute rates, with $t_0=0.005$ s. Table~\ref{tab:decode-estimates}
reports $1/T_{\mathrm{token}}$, using the mean token time across refresh
intervals.

\subsection{Analytical Prefill Latency}
\label{app:latency-estimate}

\begin{figure*}[t]
  \centering
  \includegraphics[width=\textwidth]{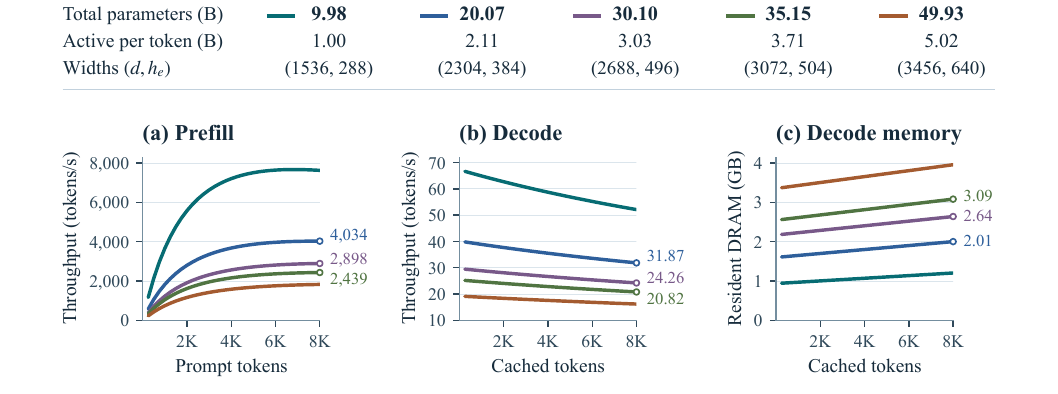}
  \caption{Projected CAPE-MoE throughput and DRAM use at batch size one.
  (a) Prefill throughput versus prompt length.
  (b) Decode throughput versus cached context length with 50\% expert reuse
  across refreshes. (c) Steady-state decode memory includes resident 3-bit
  weights, the 8-bit KV cache, and a 256 MB workspace, assuming in-place pool
  refresh. We vary model and expert widths $(d,h_e)$, scaling the dense FFN
  width and attention head counts in proportion to $d$.
  We count linear weights in the decoder blocks and routers.}
  \label{fig:span-scale-throughput}
\end{figure*}

\paragraph{Prompt routing and staging.}
Using the hardware assumptions in Appendix~\ref{app:decode-model},
we estimate model-side TTFT at batch size one, from the start
of prefill to the first output logits.
For prefill, $M$ denotes the number of distinct routed experts whose
weights are loaded per layer over the full prompt. Under the prompt-aware routing scheme used during SFT (Figure~\ref{fig:pt-sft-routing}(b)), each layer loads one Static S-MoE set ($M=16$) or one CAPE-MoE pool ($M=P=32$) per prompt. Vanilla groups Top-8 assignments by expert and streams each layer's $M=128$ experts once, assuming full coverage. We model these expert blocks as noncontiguous in flash and use the same measured random-read bandwidth of 0.5~GB/s as in decoding. Cold loads total $D_{\mathrm{load}}=L_{\mathrm{MoE}}M(3dh_e)b_w$ bytes. Other weights
are resident.

\paragraph{Operation counts.}
Every layer projects and stores $N$ K/V pairs. A full layer runs Q/O and
FFNs at all $N$ positions and attends to $N(N+1)/2$ causal pairs. With
SwiftKV, layers 21--32 build K/V from layer 20 and execute Q/O, attention
over $N$ keys, and FFNs at the final position. For each executed MoE
position, CAPE-MoE computes all 32 routed and 2 shared outputs, then
combines the selected outputs using the token's top-16 mask and
weights from Eq.~\eqref{eq:selected-softmax}. Static S-MoE computes
16 routed and 2 shared experts. Vanilla executes Top-8 with layer-local routing.
We count $4d_Q$ FLOPs per pair, where $d_Q$ is the summed query-head
dimension ($d_Q=3{,}072$ for the 10B configuration), and two per linear
multiply--accumulate. The static selector and the output layer run once.
For a prompt of $N$ tokens, the first-stage router scores all $N$
positions and the second-stage router scores the last $\min(N,33)$
positions. Layers 21--32 derive K/V entries for all $N$ positions
from $h_{20}$.
Each routing call applies the shared projection and produces a $12\times E$ matrix of expert logits per token (Section~\ref{sec:stagewise-routing}).

\begin{table}[htbp]
  \centering
  \begingroup
  \small
  \setlength{\tabcolsep}{2.5pt}
  \begin{tabular*}{\columnwidth}{@{\extracolsep{\fill}}rrrrr@{}}
    \toprule
    & & \multicolumn{2}{c}{CAPE-MoE} & \\
    \cmidrule(lr){3-4}
    Prompt & Static & w/o SwiftKV & w/ SwiftKV & Speedup \\
    \midrule
    1,024 & 196 & 336 & 279 & $1.20\times$ \\
    4,096 & 568 & 832 & 568 & $1.46\times$ \\
    8,192 & 1,257 & 1,686 & 1,073 & $1.57\times$ \\
    \bottomrule
  \end{tabular*}
  \endgroup
  \caption{Projected model-side TTFT (ms) by prompt length (tokens).
  Speedup compares CAPE-MoE with and without SwiftKV's
  SingleInputKV at fixed routing and flash traffic.}
  \label{tab:estimated-ttft}
\end{table}

\paragraph{Timing model.}
We convert body operations $O_{\mathrm{body}}$ and traffic to seconds as
\begin{equation}
\begin{aligned}
  T_{\mathrm{P}} &= \frac{O_{\mathrm{body}}}{F}
    + \frac{D_{\mathrm{load}}}{B_{\mathrm{flash}}} + T_{\mathrm{lm}} \\
  &\quad + \frac{0.5D_{\mathrm{w}} + D_{\mathrm{a}} + D_{\mathrm{KV}}
    + D_{\mathrm{load}}}{B_{\mathrm{DRAM}}} .
\end{aligned}
\end{equation}

For each block of 256 positions, $D_{\mathrm{w}}$ counts one read
of the resident weights. We count one read per prompt for the static
selector and, with SingleInputKV, for the weights of layers 21--32.
With balanced routing, Vanilla MoE reads each expert
$\lceil 8N/(128\cdot256)\rceil$ times. The prefill estimate includes
half the time required to read the model body's weights from DRAM.
$D_{\mathrm{a}}$ counts $6d$ two-byte elements per executed layer position,
assuming masked reduction within each block. $D_{\mathrm{KV}}$ covers
cache writes and the final SwiftKV queries' cache reads. The flash load
also writes $D_{\mathrm{load}}$ bytes to DRAM. $T_{\mathrm{lm}}$ takes the larger of the output layer's compute and weight-read times. We report
$N/T_{\mathrm{P}}$ at $N=8{,}192$ in Table~\ref{tab:decode-estimates}.

\end{document}